%% file: main.tex
\PassOptionsToPackage{hyphens}{url}  
\documentclass[11pt, a4paper, twocolumn, copyright, goog]{google}

\usepackage[authoryear, sort&compress, round]{natbib}
\usepackage{multirow}

\newtheorem{proposition}{Proposition}
\newtheorem{corollary}{Corollary}
\newcommand{\method}{\textsc{ShLoRA}}          
\newcommand{\pelora}{\textsc{PE-LoRA}}          
\newcommand{\globlora}{\textsc{G-LoRA}}         
\newcommand{\attnlora}{\textsc{Attn-LoRA}}      
\newcommand{\G}{G}
\newcommand{\aime}{AIME}
\newcommand{\pdef}[1]{\raisebox{\baselineskip}[0pt][0pt]{\hypertarget{pred#1}{}}\textbf{P#1}}  
\DeclareRobustCommand{\pref}[1]{\hyperlink{pred#1}{P#1}}  

\uselogo{}

\title{How Many Adapters Does a Mixture-of-Experts Model Need? Shared Expert Adapters for Efficient Tuning and Multi-Tenant Serving}

\correspondingauthor{ziyueliu@ucsb.edu, anxu@google.com}

\renewcommand{\today}{2026-12-14}

\author[1,\textdagger]{Ziyue Liu}
\author[2]{Rui Lin}
\author[2]{Xiaowen Lin}
\author[3]{Haonan Wang}
\author[2]{Ning Zhou}
\author[2]{An Xu}

\affil[1]{University of California at Santa Barbara}
\affil[2]{Google}
\affil[3]{Columbia University}

\input{sections/0_abstract}

\begin{document}

\maketitle

{\renewcommand{\thefootnote}{\textdagger}\footnotetext{Work done during an internship at Google.}}

\input{sections/1_intro}
\input{sections/2_related}
\input{sections/3_method}
\input{sections/4_experiments}
\input{sections/5_systems}
\input{sections/6_conclusion}
\input{sections/7_limitations}
\input{sections/8_ethics}

\bibliography{main}

\appendix
\input{sections/A_appendix}

\end{document}

%% file: sections/0_abstract.tex
\begin{abstract}
In Mixture-of-Experts (MoE) models, the expert layers hold most of the parameters and should therefore be the main target of parameter-efficient fine-tuning. The most natural way is to apply low-rank adaptation (LoRA) to each expert, giving every expert its own adapters trained on the tokens it received. However, pretrained MoE routers distribute downstream tokens highly unevenly, leaving many of these adapters with too few tokens to be learned reliably. To address this, we study shared expert adapters, which share one adapter across a group of experts and train it on the aggregated tokens of the entire group. We analyze this sharing structure from a bias--variance perspective and show that, at typical fine-tuning scales, the trade-off favors far fewer adapters than the number of experts. In particular, simply sharing one adapter among the experts on each expert-parallel (EP) device, which we call \method{}, already matches or outperforms per-expert LoRA with $16$--$32\times$ fewer expert-adapter parameters across data scales, training regimes, evaluation domains, and model families. The device-level sharing also benefits multi-tenant serving the most: all tokens of a tenant on a device use the same adapter weights, and each tenant occupies far less adapter memory. Exploiting this structure, our serving kernel computes the adapters $3$--$14\times$ faster than the MoE-LoRA operator in vLLM, and \method{} achieves up to $5.5\times$ higher decode throughput.
\end{abstract}

%% file: sections/1_intro.tex
\section{Introduction}

Mixture-of-Experts (MoE) has become a dominant architecture for large open language models \citep{jiang2024mixtral,deepseekv3,yang2025qwen3}. In these models, the expert layers hold most of the parameters (about 95\% in Qwen3-30B-A3B) and should therefore be the main target of parameter-efficient fine-tuning. For dense models, the standard approach is low-rank adaptation (LoRA; \citealp{hu2022lora}). Since LoRA leaves the base weights unchanged and adds a small low-rank update, a serving engine can batch the adapters of many tenants (fine-tuned variants of one base model) in a single kernel \citep{sheng2023slora,chen2023punica}, which has made LoRA widely used for multi-tenant serving.

The most natural way to apply LoRA to an MoE model is to give every expert its own adapter, trained on the tokens routed to it, as in PERFT-E \citep{liu2024perft} and DR-LoRA \citep{drlora2026}. We refer to this per-expert (PE) design as \pelora{}. It follows the dense-model practice of one adapter per weight matrix and is the most expressive choice, since every expert is adapted independently. However, its cost grows with the number of experts rather than with the size of the model, and recent MoE models adopt increasingly many and fine-grained experts \citep{dai2024deepseekmoe,deepseekv3,yang2025qwen3}. Each expert thus receives a shrinking fraction of the total fine-tuning tokens: on average a quarter in Mixtral-8$\times$7B (top-2 of 8 experts) but only a sixteenth in Qwen3-30B-A3B (top-8 of 128), and uneven routing leaves many experts with far fewer \citep{wang2024esft,muennighoff2024olmoe}.

On the system side, the adapters grow with the expert count as well. At rank 32, the per-expert adapters of one MoE layer double from about 13M parameters in Mixtral-8$\times$7B to about 26M in Qwen3-30B-A3B, although the latter is the smaller model. Each tenant stores all of these adapters, which limits how many tenants a device can host. vLLM \citep{kwon2023vllm} also applies them expert by expert, which requires regrouping and padding the tokens of each tenant in every layer. This breaks the batching of dense LoRA, where all tokens of a tenant use the same adapter.

Recent methods for fine-tuning MoE models refine how trainable capacity is distributed among experts \citep{wang2024esft,drlora2026,liu2024perft,longtail2026}. Yet few of them revisit the per-expert design itself, which ties the number of adapters to the number of experts and is the common cause of both problems. Fewer adapters would give each adapter more tokens and each tenant fewer adapters, but several experts would then share one update. This raises a natural question: does every expert need its own adapter?

\paragraph{Contributions.}
In this work, we investigate this question by studying shared expert adapters, which share one adapter across a group of experts and train it on the aggregated tokens of the entire group. Our key observation is that the number of adapters per layer controls a bias--variance trade-off. Fewer adapters reduce the estimation variance of each adapter, at the cost of assigning the same update to different experts. At typical fine-tuning scales, this trade-off favors far fewer adapters than the number of experts. Per-expert adapters therefore suffer from high variance, especially for rarely used experts. Empirically, the adapters of these experts can be removed after training without reducing accuracy. Accordingly, simply sharing one adapter among the experts on each expert-parallel device, which we call \method{}, already matches or outperforms per-expert adapters. The same sharing also reduces the serving cost of each tenant. All tokens of a tenant on a device use the same adapter weights, which restores the batching of dense LoRA. Each tenant also stores far fewer adapters. We summarize our contributions:
\begin{itemize}[itemsep=5pt]
\item We study shared expert adapters and propose \method{}, which shares one LoRA adapter among the experts on each expert-parallel device. \method{} matches or outperforms the best per-expert configuration with $16$--$32\times$ fewer expert-adapter parameters and is more efficient to serve.
\item We analyze the number of adapters per layer from a bias--variance perspective. The analysis predicts that the optimal number of adapters grows with the amount of fine-tuning data, which our experiments confirm. It also yields a post-hoc shrinkage rule that adapts to the token count of each expert and improves trained per-expert adapters without retraining.
\item We conduct extensive experiments across data scales, training regimes, evaluation domains, and model families. In these experiments, \method{} improves \aime{} accuracy over \pelora{} at matched rank by up to 8 points.
\item Exploiting per-device sharing, we design a multi-tenant serving kernel that computes the adapters $3$--$14\times$ faster than vLLM's MoE-LoRA operator. \method{} raises decode throughput by up to $5.5\times$ and end-to-end output throughput by up to $2.6\times$ with eight-way expert parallelism.
\end{itemize}

%% file: sections/2_related.tex
\section{Related Work}

\paragraph{Fine-tuning MoE models.}
LoRA \citep{hu2022lora} and its variants \citep{zhang2023adalora,li2024mixlora,wu2024mole} were designed for dense models. For MoE models, ESFT \citep{wang2024esft} fine-tunes only the task-relevant experts, and DR-LoRA \citep{drlora2026} expands the LoRA ranks of experts with high routing frequency and gradient importance. Other methods add parameter-efficient or always-active experts to each MoE layer \citep{liu2024perft,longtail2026}, and only a concurrent work \citep{lee2026ace} shares adapters among experts, at an unchanged parameter count. \method{} also cuts parameters and serving cost.

\paragraph{Pooling and shrinkage.}
When many related quantities are estimated from unequal amounts of data, pooling the estimates lowers their variance at the cost of bias. Stein's estimator shrinks each estimate toward the pooled mean, which reduces the total squared error \citep{efron1973stein}. Multi-task learning applies this idea by regularizing each task toward a common model \citep{evgeniou2004regularized} or by learning a hypothesis space shared by all tasks \citep{baxter2000model}. For LoRA, constraining or shrinking the update reduces forgetting \citep{biderman2024lora,shuttleworth2024lora}.

\paragraph{Serving many adapters.}
S-LoRA \citep{sheng2023slora} and Punica \citep{chen2023punica} batch many dense LoRA adapters in custom kernels. vLLM \citep{kwon2023vllm} also supports LoRA for MoE models, with one adapter per expert.

%% file: sections/3_method.tex
\section{Shared Expert Adapters}
\label{sec:method}

\subsection{The sharing family}
\label{sec:setup-family}

Consider an MoE layer with $N$ experts and a top-$k$ router, executed with expert parallelism over $D$ devices, where each device holds a contiguous block of $N/D$ experts. A LoRA adapter of rank $r$ on expert $e$ adds a low-rank update $\Delta W_e = B_e A_e$, with $A_e \in \mathbb{R}^{r\times d_{\mathrm{in}}}$ and $B_e \in \mathbb{R}^{d_{\mathrm{out}}\times r}$. We partition the experts of a layer into $\G$ groups, contiguous unless stated otherwise, and assign one adapter to each group, so that all experts in a group share the same $(A, B)$. This family includes one adapter per expert (\pelora{}, $\G = N$), one adapter for the whole layer (\globlora{}, $\G = 1$), and one adapter per device (\method{}, $\G = D$). Since each layer has $\G\,r\,(d_{\mathrm{in}} + d_{\mathrm{out}})$ expert-adapter parameters, $\G$ also determines the parameter and storage cost.

These designs also differ in the number of tokens used to train each adapter. Since a token contributes to the gradient of expert $e$ only when the router selects $e$, the expected gradient of expert $e$ is scaled by its routing share $p_e$ \citep{longtail2026}. On a fine-tuning set of $n$ tokens, the adapter of group $g$ is therefore trained on $n_g = n\sum_{e\in g} p_e$ tokens.

\subsection{Where per-expert adapters lose}
\label{sec:biasvar}
\label{sec:observation}

\begin{figure}[t]
\centering
\includegraphics[width=\columnwidth]{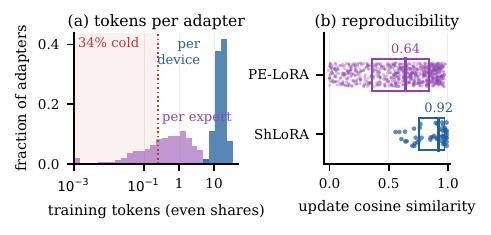}
\caption{(a) Training tokens per adapter on the 30K set: many per-expert adapters are cold (shaded), whereas per-device adapters all receive ample tokens. (b) Update similarity between two training runs (3K set, rank 32): per-expert updates are much less reproducible.}
\label{fig:obs}
\end{figure}

Figure~\ref{fig:obs}(a) shows how many training tokens each per-expert adapter receives on 30K OpenThoughts-3 examples \citep{guha2025openthoughts}, which we call the 30K set. We express each count relative to the \emph{even share}, which is the count under uniform routing. Experts below a quarter of the even share are called \emph{cold}. By this measure, 34\% of the experts are cold and 4\% receive less than a hundredth of the even share. In contrast, even the coldest per-device adapter receives 4.3 times the even share of an expert. Ling-mini-2.0 \citep{ling2025}, which has twice as many experts per layer, is similarly skewed, with 28\% of its experts cold (Appendix~\ref{app:mech}). This suggests that the imbalance is common to pretrained routers, even those trained with load balancing \citep{fedus2022switch,qiu2025demons}.

An adapter trained on few tokens yields a noisy estimate of its update. Sharing changes both the number of estimates in a layer and the number of tokens used to train each of them. We therefore compare the designs by their expected error. Let $\theta_e^\star$ be the update that expert $e$ would learn from unlimited fine-tuning data, and let $q_e$ be its routing share in the evaluation data. An adapter trained on $n_g$ tokens recovers its target up to an estimation error with expected squared norm $d\sigma^2/n_g$, where $\sigma^2$ is the gradient noise of one token and $d$ is the dimension of the update (Appendix~\ref{app:pooling}). A shared adapter gives all experts in its group the same update, whose target $\mu_g^\star$ is the average of their targets weighted by $p_e$. Let $\hat\theta_e$ be the update that expert $e$ receives after training, which under sharing is the estimate of its group. We measure a design by the distance between the update of each expert and its target, weighted by how often the router selects the expert on the evaluation data: $R_q = \sum_e q_e\|\hat\theta_e - \theta_e^\star\|^2$. The following proposition, proved in Appendix~\ref{app:pooling}, decomposes this error.

\begin{proposition}[Bias--variance decomposition]
\label{prop:pooling}
Let the estimation errors of different experts be independent, with expected squared norm $d\sigma^2/(np_e)$ for a per-expert adapter, and let $P_g = \sum_{e\in g} p_e$ and $Q_g = \sum_{e\in g} q_e$ be the token shares of group $g$ in the fine-tuning and evaluation data. Then the expected error of a partition of the $N$ experts into $\G$ groups is
\begin{equation}
\mathbb{E}\,R_q \;=\; \underbrace{\sum_{g}\sum_{e\in g} q_e \big\|\theta_e^\star - \mu_g^\star\big\|^2}_{\mathrm{bias}} \;+\; \underbrace{\frac{d\sigma^2}{n} \sum_{g}\frac{Q_g}{P_g}}_{\mathrm{variance}}.
\label{eq:risk}
\end{equation}
\end{proposition}

\noindent The bias term measures the distance between the target of each expert and the shared target of its group. The variance term is the estimation error of each group's update, $d\sigma^2/n$ per group, scaled by the ratio of the group's routing shares in the evaluation and training data. Per-expert adapters have no bias and the largest variance, whereas a single adapter per layer has the smallest variance and the largest bias. Sharing reduces the error whenever the variance it removes exceeds the bias it introduces. The error $R_q$ cannot be measured directly, since the targets are unknown, but a design with a lower $R_q$ also has a lower held-out negative log-likelihood (NLL), as Appendix~\ref{app:pooling} shows. We therefore use held-out NLL to test the analysis in Section~\ref{sec:exp}.

\subsection{How many adapters the data can support}
\label{sec:units}

We first consider matched routing, where the router distributes evaluation tokens in the same proportions as training tokens ($q = p$). Every ratio $Q_g/P_g$ then equals one, and each adapter adds the same variance $d\sigma^2/n$ regardless of its token count. The adapter of a cold expert has a noisier estimate, but its expert is selected proportionally less often on the evaluation data, and the two effects cancel.

\begin{corollary}[Variance per adapter]
\label{cor:matched}
If $q = p$, the variance term of Equation~\eqref{eq:risk} equals $(d\sigma^2/n)\,\G$ for every partition into $\G$ groups.
\end{corollary}

\noindent The variance term therefore grows with the number of adapters and decreases as the fine-tuning set expands. The targets $\theta_e^\star$ are defined by unlimited data, so the bias term does not depend on $n$. It depends only on the grouping, and it decreases whenever a group is split, since each of the two new groups then receives an update closer to the targets of its own experts. The following corollary quantifies this trade-off \citep{geman1992neural}.

\begin{corollary}[Splitting a group]
\label{cor:split}
If $q = p$, splitting a group into two groups $a$ and $b$ increases the variance term by $d\sigma^2/n$ and decreases the bias term by $\frac{P_aP_b}{P_a+P_b}\,\|\mu_a^\star-\mu_b^\star\|^2$. Over any fixed family of partitions, the number of groups that minimizes Equation~\eqref{eq:risk} does not decrease as $n$ grows.
\end{corollary}

\noindent Corollary~\ref{cor:split} gives a simple rule. Starting from a single adapter per layer, splitting a group reduces the expected error if the bias it removes exceeds the added variance $d\sigma^2/n$, and the optimal number of adapters is reached when no further split reduces the error. Two consequences follow. First, when some splits remove more bias than the variance they add and others remove less, both ends of the family are suboptimal: a single adapter misses the useful splits, and per-expert adapters include the harmful ones. At typical fine-tuning scales, $d\sigma^2/n$ exceeds most of these bias reductions, and the trade-off therefore favors far fewer adapters than the number of experts (Section~\ref{sec:data}). Second, the optimal number of adapters grows with data because the bias that a split removes stays the same while the variance $d\sigma^2/n$ that it adds decreases as $n$ grows. Beyond the optimum, each further split adds $d\sigma^2/n$ but removes little bias, and this term also falls with more data. This dependence on data size is our first prediction (\pdef{1}): as the fine-tuning set grows, the optimal number of adapters increases, and the error grows more slowly beyond this optimum.

\subsection{Where the noise sits and how to remove it}
\label{sec:noise}

Although every adapter contributes equally to the variance term under matched routing (Corollary~\ref{cor:matched}), the estimation error of each per-expert adapter, $d\sigma^2/n_e$ with $n_e = np_e$, is largest for cold experts. Trained adapters show this noise directly. Across two training runs on a 3K subset of the 30K set, which we call the 3K set, the updates of per-expert adapters have a median cosine similarity of only 0.64, and the similarity falls as low as zero (Figure~\ref{fig:obs}b). The per-device adapters of \method{}, which aggregate the tokens of their experts, reach a median of 0.92, and none falls below 0.55.

Part of this noise can be removed after training. A trained update consists of the true update and its estimation error, and scaling the update by a factor $w$ scales both parts. Keeping the full update ($w = 1$) retains all of the error, whereas removing it ($w = 0$) also discards the true update. The following proposition gives the optimal factor.

\begin{proposition}[Shrinkage]
\label{prop:shrink}
Let $\hat\theta_e$ estimate a target $\theta_e^\star$ with $\|\theta_e^\star\|^2 = d\tau^2$, and let its estimation error have expected squared norm $d\sigma^2/n_e$. Keeping a fraction $w$ of the estimate gives the expected error $(1-w)^2 d\tau^2 + w^2 d\sigma^2/n_e$, where the first term is the discarded part of the true update and the second is the retained part of the error. This error is minimized at
\begin{equation}
w_e \;=\; \frac{n_e}{n_e + \kappa}, \qquad \kappa = \sigma^2/\tau^2,
\label{eq:shrink}
\end{equation}
where it is below the unshrunk error $d\sigma^2/n_e$.
\end{proposition}

\noindent The constant $\kappa$ is the token count at which the size of the true update and the noise in its estimate are equal: an adapter trained on many more tokens than $\kappa$ is mostly kept, and one trained on far fewer is mostly removed. This rule is the linear shrinkage that underlies the James--Stein estimator \citep{efron1973stein}. The proposition also shows when an adapter can be removed: for an expert trained on fewer tokens than $\kappa$, removing its adapter gives a lower error ($d\tau^2$) than keeping it unchanged ($d\sigma^2/n_e$). Cold experts are the most likely to fall in this range. This leads to our second prediction (\pdef{2}): removing the adapters of cold experts from a trained per-expert model does not increase held-out NLL, whereas removing the same number of randomly chosen adapters does, and keeping only the cold adapters does not lower held-out NLL compared with no expert adapters. Since shrinking by $w_e$ gives a lower error than both keeping and removing, our third prediction (\pdef{3}) is that shrinking the update of each expert by Equation~\eqref{eq:shrink} after training lowers held-out NLL.

\subsection{When evaluation routes differently}
\label{sec:shift}

Corollary~\ref{cor:matched} assumes matched routing. This assumption may not hold on a new task, where the variance term becomes $(d\sigma^2/n)\sum_g Q_g/P_g$. A group whose share of evaluation tokens exceeds its share of training tokens then contributes more than $d\sigma^2/n$. The sum can increase or decrease, and sharing bounds how much it can increase.

\begin{proposition}[Routing shift]
\label{prop:shift}
Fix the training routing $p$. Merging two groups never increases $\sum_g Q_g/P_g$ for any evaluation routing $q$, and for a given partition its maximum over $q$ is $1/\min_g P_g$, the inverse training share of the coldest group.
\end{proposition}

\noindent The worst case is therefore determined by the coldest adapter. For per-expert adapters, this is the coldest expert of the layer. For per-device sharing, it is the coldest device, whose share is more than an order of magnitude larger (Figure~\ref{fig:obs}a). This leads to our last prediction (\pdef{4}): under a routing shift, the variance term of per-expert adapters increases sharply, while that of per-device sharing stays close to $(d\sigma^2/n)\,\G$, its value under matched routing.

\subsection{How to group the experts}
\label{sec:grouping}

Equation~\eqref{eq:risk} leaves two design choices: the number of adapters and the grouping of experts. Section~\ref{sec:units} shows that the amount of data determines the first. To study the second, we train 32 adapters per layer under different groupings on the 3K set at rank 32 (Appendix~\ref{app:grouping}). Contiguous groups, random groups, and groups balanced by token count reach similar \aime{} accuracy, as do groups in which the most frequently routed experts each have their own adapter. In contrast, grouping the most frequently routed experts together reduces accuracy by 7 to 8 points. This result is consistent with Proposition~\ref{prop:shift}, since the remaining groups then have the smallest training shares and thus the largest worst-case variance. As long as the most frequently routed experts are not grouped together, the grouping can therefore be chosen for practical reasons.

The serving system provides such a reason. Under expert parallelism, each device already gathers the tokens routed to its experts. With a kernel designed for this structure, one adapter per device thus amounts to a single dense product over the gathered activations (Section~\ref{sec:systems}). Since these tokens are also local during training, per-device sharing adds no communication. We therefore use the per-device design, \method{}, by default. Any $\G$ that is a multiple of $D$ keeps the same kernel structure, and we use finer groupings when a model benefits from them (Section~\ref{sec:generality}).

%% file: sections/4_experiments.tex
\section{Experiments}
\label{sec:exp}

\subsection{Setup}
\label{sec:exp-setup}

\paragraph{Models and adapters.}
Our main model is Qwen3-30B-A3B \citep{yang2025qwen3}, with 48 layers of 128 experts and top-8 routing, trained with eight-way expert parallelism (EP8). All methods apply LoRA at the same rank to the attention projections and differ only in the expert adapters. We compare one adapter per expert (\pelora{}, $\G=128$), one per device (\method{}, $\G=8$), one per layer (\globlora{}, $\G=1$), and a hierarchical variant (\textsc{Hier}) that shares one LoRA factor per layer and the other per device. \method{} thus has $16\times$ fewer expert-adapter parameters than \pelora{} at the same rank, since each device holds 16 experts.

\paragraph{Data.}
For supervised fine-tuning, we use four reasoning sets with 1K to 30K examples: s1K \citep{muennighoff2025s1}, a 3K subset of Bespoke-Stratos-17k \citep{bespoke_stratos} (BS-3K), and the nested 3K and 30K subsets of OpenThoughts-3 \citep{guha2025openthoughts}. For reinforcement learning (RL), we use DAPO-Math-17K \citep{yu2025dapo}.

\paragraph{Protocol.}
For supervised fine-tuning, we sweep the learning rate for each data set, method, and rank (32, 64, and 128 unless stated otherwise) and report the best result by \aime{} accuracy (Appendix~\ref{app:hparams}). Our primary metric is \aime{} accuracy on the 2024 problems, averaged over 64 samples (mean@64). To test the analysis of Section~\ref{sec:method}, we report held-out NLL on a prompt-disjoint set (Appendix~\ref{app:heldout}).

\subsection{The parameter--quality frontier}
\label{sec:main}

\begin{figure*}[t]
\centering
\includegraphics[width=\textwidth]{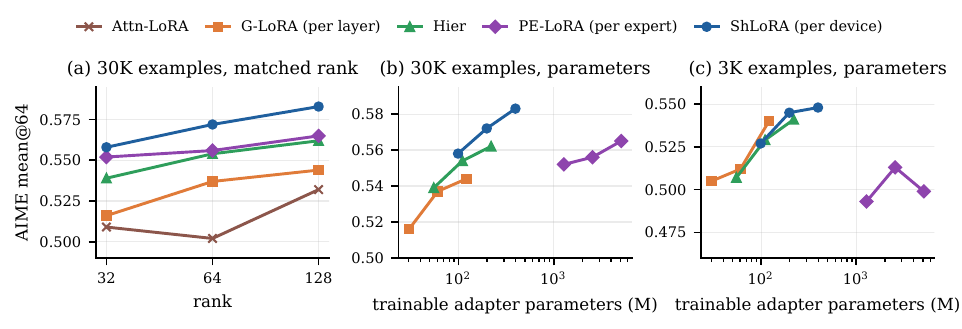}
\caption{\aime{} on Qwen3-30B-A3B. (a) Matched rank on the 30K set, with attention-only LoRA (\attnlora{}) for reference. (b, c) Designs against trainable adapter parameters on the 30K and 3K sets.}
\label{fig:main}
\end{figure*}

Table~\ref{tab:main} and Figure~\ref{fig:main}(a) compare the designs at matched rank. \method{} matches or exceeds the \aime{} accuracy of \pelora{} in all twelve combinations of data set and rank, by up to 8 points on s1K, although \pelora{} has $16\times$ more expert-adapter parameters at each rank. The additional parameters of per-expert adapters therefore do not translate into higher accuracy. For reference, Figure~\ref{fig:main}(a) also includes the setting without expert adapters, in which LoRA is applied only to the attention projections (\attnlora{}). This setting has the lowest accuracy at every rank, which confirms that the expert layers should be adapted.

A matched rank still leaves the designs with different parameter counts. To compare them at equal cost, Figure~\ref{fig:main}(b,c) plots \aime{} accuracy against trainable adapter parameters, where the best design at each parameter count forms the parameter--quality frontier. On both the 30K and the 3K set, this frontier consists only of shared designs, and \pelora{} lies below it. Every \pelora{} model is matched or outperformed by a \method{} model with at least $16\times$ fewer expert-adapter parameters. Sharing adapters among experts thus achieves a better trade-off between parameters and accuracy.

\begin{table}[t]
\centering\footnotesize
\setlength{\tabcolsep}{4pt}
\begin{tabular}{llccc}
\toprule
Data & Method & $r{=}32$ & $r{=}64$ & $r{=}128$ \\
\midrule
\multirow{2}{*}{s1K} & \pelora{} & .440 & .477 & .445 \\
 & \method{} & \textbf{.483} & \textbf{.518} & \textbf{.526} \\
\midrule
\multirow{2}{*}{BS-3K} & \pelora{} & .453 & .460 & .471 \\
 & \method{} & \textbf{.515} & \textbf{.502} & \textbf{.512} \\
\midrule
\multirow{4}{*}{3K} & \globlora{} & .505 & .512 & .540 \\
 & \textsc{Hier} & .507 & .529 & .541 \\
 & \pelora{} & .493 & .513 & .499 \\
 & \method{} & \textbf{.527} & \textbf{.545} & \textbf{.548} \\
\midrule
\multirow{4}{*}{30K} & \globlora{} & .516 & .537 & .544 \\
 & \textsc{Hier} & .539 & .554 & .562 \\
 & \pelora{} & .552 & .556 & .565 \\
 & \method{} & \textbf{.558} & \textbf{.572} & \textbf{.583} \\
\bottomrule
\end{tabular}
\caption{\aime{} mean@64 of Qwen3-30B-A3B at matched rank on the four fine-tuning sets.}
\label{tab:main}
\end{table}

\subsection{The data-size effect}
\label{sec:data}

\begin{figure*}[t]
\centering
\includegraphics[width=\textwidth]{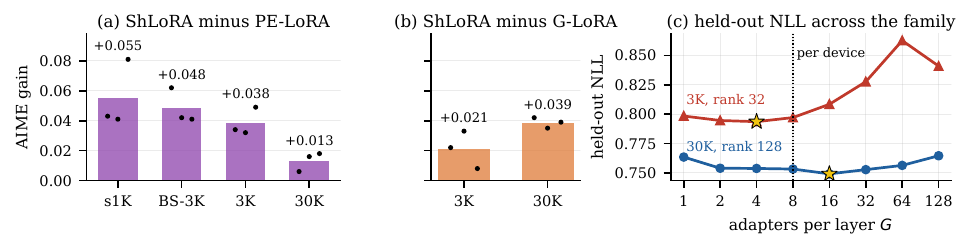}
\caption{(a, b) \aime{} gain of \method{} over both ends of the family, averaged over ranks (dots: ranks). (c) Held-out NLL across the family, at one learning rate on 3K and the best for each $\G$ on 30K (stars: minima).}
\label{fig:datascale}
\end{figure*}

The analysis of Section~\ref{sec:units} predicts that, as the fine-tuning set grows, the optimal number of adapters increases and the error rises more slowly beyond this optimum (\pref{1}). We verify this prediction on held-out NLL, which Section~\ref{sec:biasvar} relates to the error $R_q$, by training the whole family, from one adapter per layer to one per expert, on the 3K and 30K sets (Figure~\ref{fig:datascale}c). Consistent with both parts of \pref{1}, the minimum of held-out NLL moves from four to sixteen adapters per layer with ten times more data, and the increase from this minimum to one adapter per expert shrinks by a factor of three. Both changes follow from Corollary~\ref{cor:split}: more data reduce the variance that each additional adapter adds.

We then extend this test to \aime{} accuracy, our downstream evaluation. If the optimum moves toward more adapters as the data grow, the gain of \method{} over \pelora{} should shrink, and its gain over \globlora{} should grow. Across the four fine-tuning sets, the gain over \pelora{} falls from more than five points on s1K to about one point on the 30K set, whereas the gain over \globlora{} nearly doubles from the 3K to the 30K set (Figure~\ref{fig:datascale}a,b). This growth is also visible in Figure~\ref{fig:main}(b,c), where the shared designs overlap on the 3K set but separate by granularity on the 30K set, with \textsc{Hier} between \globlora{} and \method{}. Both metrics thus place the optimum far below one adapter per expert, even on the 30K set.

\subsection{Deletion and shrinkage tests}
\label{sec:why}

\begin{table}[t]
\centering\footnotesize
\setlength{\tabcolsep}{2.5pt}
\begin{tabular}{@{}lcc@{}}
\toprule
\pelora{} $r{=}128$, 30K & $\Delta$NLL & \aime{} \\
\midrule
full adapter & --- & .565 \\
\;$-$ cold adapters & $-.0018$ & .567 \\
\;$-$ same number, random & $+.017$ & .506 \\
cold adapters only (vs.\ no expert adapters) & $+.0072$ & --- \\
\midrule
shrink by token count ($\kappa{=}0.25$) & $-.0066$ & \textbf{.594} \\
uniform, same norm ($\times0.71$) & $+.0019$ & .570 \\
\bottomrule
\end{tabular}
\caption{Edits of the 30K rank-128 \pelora{} adapter. $\Delta$NLL is relative to the unedited adapter unless noted.}
\label{tab:ablate}
\end{table}

The analysis attributes the weakness of per-expert adapters to the noise in the adapters of cold experts (\pref{2} and \pref{3}). We verify this attribution directly by editing the rank-128 \pelora{} adapter trained on the 30K set (Table~\ref{tab:ablate}).

\paragraph{\pref{2}: cold adapters can be removed without loss.}
If the adapters of cold experts are dominated by noise, removing them should not degrade the model. Setting the adapters of all cold experts, about a third of all expert adapters, to zero indeed slightly improves held-out NLL and leaves \aime{} accuracy unchanged (Table~\ref{tab:ablate}). Removing the same number of random adapters instead increases held-out NLL and reduces \aime{} accuracy by 6 points, which shows that the result is specific to cold experts. Conversely, kept as the only expert adapters, the cold adapters lower the training loss but increase held-out NLL compared with no expert adapters. This is the behavior that \pref{2} predicts for adapters dominated by noise. The cold adapters can also be removed without loss on the 3K set and on Ling-mini-2.0 (Appendices~\ref{app:surgery3k} and~\ref{app:ling}).

\paragraph{\pref{3}: shrinkage by token count lowers held-out NLL.}
The shrinkage of Equation~\eqref{eq:shrink} is a milder modification than removal, since it keeps a fraction of each update that grows with its token count. In practice $\kappa$ is unknown, so we try several values and keep the one that fits the held-out set best. This shrinkage lowers held-out NLL, as \pref{3} predicts, and also raises \aime{} accuracy by about 3 points (Table~\ref{tab:ablate}). Scaling all updates by one common factor to the total squared norm of the shrunk adapter does not lower held-out NLL, so the improvement comes from weighting by token count. The selected $\kappa$ equals the cold threshold, so the adapters that keep less than half of their update are exactly those that the deletion test removed without loss. Appendix~\ref{app:shrinkall} confirms these gains for all six per-expert adapters on the 3K and 30K sets. Shrinkage also improves \method{}, which remains at least on par on the 30K set.

\subsection{Generalization across training regimes, domains, and models}
\label{sec:generality}

The preceding experiments fine-tune one model with supervised learning and evaluate it on mathematical reasoning. We now vary the training regime, the evaluation domain, and the model.

\paragraph{Reinforcement learning.}
RL provides a sparser training signal per token than supervised fine-tuning, which should make sharing even more beneficial. We train \method{} and \pelora{} from the base model with GSPO \citep{zheng2025gspo} for 160 steps on DAPO-Math-17K. \method{} matches \pelora{} at rank 32 and exceeds it at ranks 64 and 128, where its gain at rank 128, 3.8 points, is twice that of supervised fine-tuning on the 30K set (Appendix~\ref{app:rl}).

\paragraph{Routing shift.}
\pref{4} predicts that a routing shift between training and evaluation sharply increases the variance term of per-expert adapters but barely affects that of per-device sharing. \aime{} already shifts the routing, since cold experts receive 12.6\% of its tokens but only 3.3\% of the training tokens. Under this shift, the variance term of per-expert adapters typically rises to 2.4 times its value under matched routing, whereas that of per-device sharing rises by only 3\%, as \pref{4} predicts.

\paragraph{Science and coding.}
The 3K-trained \method{} models also outperform \pelora{} on GPQA-Diamond \citep{rein2023gpqa} and LiveCodeBench v6 \citep{jain2024livecodebench} at every rank, by up to 4 points on GPQA-Diamond (Appendix~\ref{app:ood}).

\paragraph{Ling-mini-2.0.}
Ling-mini-2.0 \citep{ling2025} tests whether the benefit of sharing carries over to a model with 256 smaller experts per layer, 32 on each of 8 devices. Here, \method{} shares one adapter among 32 experts, and we also test a finer grouping with one adapter per 8 experts. On s1K, the shared designs again form the parameter--quality frontier (Appendix~\ref{app:lingbs}). Sharing among eight experts already matches the best \pelora{} model at rank 32, with about $30\times$ fewer parameters, and so does \method{} at rank 128, with $32\times$ fewer expert-adapter parameters than \pelora{}. On BS-3K, \method{} matches the best \pelora{} model with $32\times$ fewer expert-adapter parameters.

%% file: sections/5_systems.tex
\section{Multi-Tenant Serving}
\label{sec:systems}

Per-device sharing also benefits multi-tenant serving, where many fine-tuned variants of one base model are served together and each request uses the adapter of its tenant. We compare our kernel for \method{} with the state-of-the-art MoE-LoRA operator of vLLM for \pelora{} (Appendix~\ref{app:serving-baseline}).

\paragraph{Per-expert adapters in vLLM.}
In each decode step, every token is routed to $k=8$ experts, and each expert-parallel device processes the (token, expert) rows of its resident experts. With one adapter per expert, the rows are grouped by tenant and expert in every layer, since routing changes across layers. This grouping is built on the GPU, and its size is unknown when the operator is launched. The fused MoE-LoRA operator of vLLM \citep{kwon2023vllm,aws2026multilora} therefore launches for each tenant a fixed grid of blocks that covers any grouping, and only the blocks of the selected experts perform computation. Each block computes both low-rank products in one program, which keeps the intermediate result in registers. Each tenant also stores one low-rank pair per resident expert.

\begin{figure}[t]
\centering
\includegraphics[width=\columnwidth]{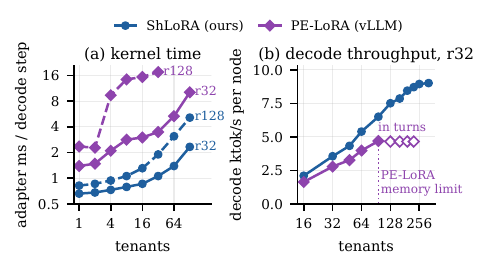}
\caption{Serving at EP8. (a) Adapter kernel time per step. (b) Decode throughput at a 1,780-token context.}
\label{fig:serving}
\end{figure}

\paragraph{Serving per-device adapters.}
With one adapter per device, all rows of a tenant on a device use the same weights regardless of their experts. We therefore build the row list of each tenant once per step and reuse it in all 48 layers. Instead of a fixed grid, our kernel launches one block per 16 rows of a tenant (Appendix~\ref{app:serving-kernel}). Each tenant stores one low-rank pair per device, which reduces its expert-adapter memory by $16\times$.

\paragraph{Setup.}
We serve Qwen3-30B-A3B with vLLM 0.25 on eight H100 GPUs at EP8 as in training, and only the expert adapters differ. We measure decode throughput with one request per tenant, ranks from 16 to 128, and contexts from 64 to 16,384 tokens. For each design, we add tenants until the engine runs out of memory, the KV cache cannot hold all requests, or throughput passes its peak, and we serve further tenants in turns (Appendix~\ref{app:serving-protocol}).

\paragraph{Results.}
\method{} computes the adapters $3.0$--$4.4\times$ faster than the vLLM operator at ranks 16--64 with 16 or more tenants (Figure~\ref{fig:serving}a and Table~\ref{tab:serving}). At rank 128 and 4--32 tenants, \method{} is $9$--$14\times$ faster, since the vLLM program runs out of registers (Appendix~\ref{app:serving-baseline}). The adapters are only one part of the decode step, so the full step speeds up less. With the same number of tenants at a context of 1,780 tokens, it is $1.3$--$1.4\times$ faster at rank 32 (Figure~\ref{fig:serving}b). The larger difference comes from tenant capacity. \pelora{} holds at most 192 tenants in device memory at rank 16 and only 32 at rank 128. In contrast, \method{} serves 160--320 tenants before reaching its own memory limit or throughput peak. Its peak decode throughput is therefore $1.5$--$4.1\times$ higher at this context and up to $5.5\times$ higher across contexts (Appendix~\ref{app:serving-results}). End-to-end serving of 512 requests at rank 32, which also includes prefill and adapter loading, confirms these gains: \method{} delivers $1.24$--$2.60\times$ more output tokens per second at EP8. The gain grows with the number of tenants, since \pelora{} keeps only 32--64 adapters resident and loads the others from CPU memory. Its median time to first token then rises from 0.7~s to 4.8~s or more, whereas that of \method{} stays between 0.6 and 1.3~s unless requests have to queue (Appendix~\ref{app:serving-e2e}).

%% file: sections/6_conclusion.tex
\section{Conclusion}
In this work, we studied shared expert adapters for MoE models and showed from a bias--variance perspective that, at typical fine-tuning scales, the trade-off favors far fewer adapters than the number of experts. In particular, \method{}, which shares one adapter among the experts on each device, matches or outperforms per-expert LoRA with $16$--$32\times$ fewer expert-adapter parameters across data scales, training regimes, evaluation domains, and model families. The same sharing lets our serving kernel compute the adapters $3$--$14\times$ faster than the MoE-LoRA operator in vLLM and allows a node to host many more tenants.

%% file: sections/7_limitations.tex
\section*{Limitations}
We evaluate \method{} on MoE models with 128 and 256 experts per layer and have not yet evaluated larger models with many large experts, such as DeepSeek-V3. Most results come from a single training run per configuration. Each method is compared at the learning rate that gives its best \aime{} accuracy. Our serving measurements use one engine version and one node type, and the decode measurements use one request per tenant. Other serving configurations remain to be evaluated.

%% file: sections/8_ethics.tex
\section*{Ethical Considerations}
This work uses publicly released models and data sets in accordance with their licenses and involves no human subjects or personal data. Since shared expert adapters reduce the cost of fine-tuning and serving many customized models, they may also facilitate the deployment of such models for harmful purposes. Models fine-tuned in this way inherit the biases and failure modes of their base models and training data, so they require the same safeguards as other deployed language models.

%% file: sections/A_appendix.tex
\section{Additional Mechanism Measurements}
\label{app:mech}

\paragraph{Gradient signal-to-noise per expert.}
On 64 training examples of the 30K set and six layers of the base model, we compute the gradient of each expert's down-projection weight on every example and average it over the examples. The signal-to-noise ratio of an expert is the squared norm of this mean gradient minus its variance, which removes the contribution of the noise, divided by the same variance. The median ratio of the cold experts is 13 to 22 times lower than that of the other experts, depending on the layer.

\paragraph{Routing imbalance.}
We count the training tokens of each expert with the router of the base model on 1.2M tokens of randomly sampled training examples. For Ling-mini-2.0, we use s1K training examples and the router's own group-limited top-8 selection. On Ling-mini-2.0, 28\% of the experts are cold and 16\% receive less than a tenth of the even share, compared with 34\% and 20\% for Qwen3-30B-A3B on the 30K set. Grouping the experts into adapters of 8, 16, and 32 experts reduces the fraction of adapters below a quarter of their own even share to 1.9\%, 0.3\%, and 0\%.

\paragraph{Structure of the learned updates.}
Under \pelora{}, the updates of different experts are mutually orthogonal (mean pairwise cosine 0.000). Each of these updates is also close to rank one (stable rank 1.8 at rank 128). In contrast, the shared updates have much higher stable ranks: 16.7 for \method{}, 26.8 for the hierarchical variant, and 31.8 for \globlora{}. Shared adapters therefore use much more of their rank.

\section{Proofs for Sections~\ref{sec:biasvar}--\ref{sec:shift}}
\label{app:pooling}

\paragraph{Error of a single adapter.}
The update of an adapter is the average, over the $n_g$ tokens routed to it, of per-token gradient contributions. Each contribution equals the target of the expert that processes the token plus zero-mean noise with variance $\sigma^2$ per coordinate after whitening by a common local curvature. Averaging $n_g$ independent terms divides the variance by $n_g$. Each of the $d$ coordinates of the error therefore has variance $\sigma^2/n_g$, and the expected squared norm of the error is $d\sigma^2/n_g$. For a per-expert adapter $n_g = np_e$, and for the adapter of group $g$, $n_g = nP_g$.

\paragraph{Proposition~\ref{prop:pooling} and Corollary~\ref{cor:matched}.}
Let $z_e = \theta_e^\star + \varepsilon_e$ with $\mathbb{E}\varepsilon_e = 0$, $\operatorname{Cov}(\varepsilon_e) = (\sigma^2/np_e) I_d$, and independent errors. The pooled estimator of group $g$ is $\widehat\mu_g = P_g^{-1}\sum_{e\in g} p_e z_e$, whose noise has covariance $P_g^{-2}\sum_{e\in g} p_e^2 (\sigma^2/np_e) I_d = (\sigma^2/nP_g) I_d$. For $e \in g$, $\widehat\mu_g - \theta_e^\star = (\mu_g^\star - \theta_e^\star) + \overline\varepsilon_g$, and the cross term vanishes in expectation. Weighting by $q_e$ and summing gives Equation~\eqref{eq:risk}. Singleton groups give the variance $(d\sigma^2/n)\sum_e q_e/p_e$. Under $q = p$, each group ratio equals one, which gives Corollary~\ref{cor:matched}. The derivation assumes a common local curvature and isotropic noise. With expert-dependent noise levels, the variance term at $q = p$ is no longer exactly $(d\sigma^2/n)\,\G$, but the decomposition into a pooled variance and a sharing bias still holds. Section~\ref{sec:generality} reports how much $\sum_e q_e/p_e$ and $\sum_g Q_g/P_g$ grow on \aime{} prompts relative to matched routing.

\paragraph{Held-out NLL.}
Let $L(\theta)$ be the expected held-out NLL as a function of the experts' updates. The held-out set is drawn from the same distribution as the fine-tuning set. The targets $\theta^\star$ therefore minimize $L$, and the gradient of $L$ vanishes at $\theta^\star$. The update of an expert changes the model output only on the tokens routed to it. We neglect the curvature between experts that process the same token, so that the curvature of $L$ at $\theta^\star$ is block-diagonal across experts. We also use the common local curvature of the error model above, $c$ per routed token, so that the block of expert $e$ is $c\,q_e I_d$. When the trained updates are close to their targets, a second-order expansion of $L$ around $\theta^\star$ gives $L(\hat\theta) - L(\theta^\star) = \tfrac{c}{2}\sum_e q_e\|\hat\theta_e - \theta_e^\star\|^2 = \tfrac{c}{2}R_q$. Since $L(\theta^\star)$ does not depend on the design, a design that lowers $\mathbb{E}R_q$ lowers the expected held-out NLL in proportion. The number of adapters that minimizes $\mathbb{E}R_q$ therefore also minimizes the expected held-out NLL.

\paragraph{Corollary~\ref{cor:split}.}
Under $q = p$, the variance term is $(d\sigma^2/n)\G$, and the split therefore adds $d\sigma^2/n$ to it. For the bias term, with $\mu_g^\star = (P_a\mu_a^\star + P_b\mu_b^\star)/(P_a+P_b)$,
\begin{align*}
\sum_{e\in g} p_e\|\theta_e^\star-\mu_g^\star\|^2 &= \sum_{e\in a} p_e\|\theta_e^\star-\mu_a^\star\|^2 \\
&\quad + \sum_{e\in b} p_e\|\theta_e^\star-\mu_b^\star\|^2 \\
&\quad + P_a\|\mu_a^\star-\mu_g^\star\|^2 \\
&\quad + P_b\|\mu_b^\star-\mu_g^\star\|^2,
\end{align*}
where the last two terms sum to $P_aP_b/(P_a+P_b)\,\|\mu_a^\star-\mu_b^\star\|^2$, which is exactly the bias removed by the split. For monotonicity, let $D_\G$ be the smallest bias among the admissible partitions into $\G$ groups, and let $\lambda = d\sigma^2/n$. The best number of groups is then $\G^\star(\lambda) \in \arg\min_\G \{D_\G + \lambda\G\}$. If $\lambda_1 > \lambda_2$ (less data) and $\G_i$ is optimal at $\lambda_i$, then $D_{\G_1} + \lambda_1\G_1 \le D_{\G_2} + \lambda_1\G_2$ and $D_{\G_2} + \lambda_2\G_2 \le D_{\G_1} + \lambda_2\G_1$. Adding the two inequalities gives $(\lambda_1-\lambda_2)(\G_1-\G_2) \le 0$. Since $\lambda_1 > \lambda_2$, it follows that $\G_1 \le \G_2$.

\paragraph{Proposition~\ref{prop:shrink}.}
Let $\hat\theta_e = \theta_e^\star + \varepsilon_e$ with $\mathbb{E}\varepsilon_e = 0$ and $\mathbb{E}\|\varepsilon_e\|^2 = d\sigma^2/n_e =: dv_e$. Then $w\hat\theta_e - \theta_e^\star = (w-1)\theta_e^\star + w\varepsilon_e$, and the cross term vanishes in expectation, which gives $(1-w)^2 d\tau^2 + w^2 dv_e$. Setting the derivative with respect to $w$ to zero gives $w_e = \tau^2/(\tau^2+v_e) = n_e/(n_e+\sigma^2/\tau^2)$, and the minimum $d\,\tau^2 v_e/(\tau^2+v_e)$ is lower than the value $dv_e$ at $w=1$ whenever $\tau^2$ and $v_e$ are finite and positive. The same computation with a center $\mu$ gives $\mu + w_e(\hat\theta_e-\mu)$, where $d\tau^2$ is the squared distance between the target and $\mu$. Section~\ref{sec:why} uses the pretrained weights as the center.

\paragraph{Proposition~\ref{prop:shift}.}
(i) Merging $a$ and $b$ replaces $Q_a/P_a + Q_b/P_b$ with $(Q_a+Q_b)/(P_a+P_b) \le Q_a/P_a + Q_b/P_b$, and any coarsening is a sequence of merges. (ii) $S_{\mathcal P}(q) = \sum_e q_e/P_{g(e)}$ is linear in $q$ over the simplex, and its supremum is therefore attained at a vertex and equals $\max_g 1/P_g$. With $P_g = 1/\G$ for all $g$, $S = \G\sum_g Q_g = \G$. For singleton groups, the bound is $1/\min_e p_e$.

\section{Grouping the Experts}
\label{app:grouping}
\begin{table}[t]
\centering\footnotesize
\begin{tabular}{lc}
\toprule
Grouping of the 128 experts into 32 adapters & \aime{} \\
\midrule
Contiguous & .544 \\
Random & .533 \\
Balanced by token count & .532 \\
Frequently routed experts alone & .536 \\
Frequently routed experts together & .465 \\
\bottomrule
\end{tabular}
\caption{\aime{} of 32 adapters per layer under different groupings of the experts (3K set, rank 32).}
\label{tab:grouping}
\end{table}
Table~\ref{tab:grouping} gives the results of Section~\ref{sec:grouping}. Each grouping assigns the 128 experts of every layer to 32 adapters. Contiguous and random groups contain four experts each, and balanced groups receive similar numbers of tokens. In the fourth grouping, the 31 most frequently routed experts each have their own adapter and the other 97 experts share one. The last grouping reverses this, so that the 97 most frequently routed experts share one adapter. Token counts are measured on the 30K set, and all five models are trained at a learning rate of $5\times10^{-4}$.

\section{Shrinkage Across Settings}
\label{app:shrinkall}
Table~\ref{tab:shrinkall} applies the shrinkage of Section~\ref{sec:why} to the per-expert adapters of Table~\ref{tab:main} on the 3K and 30K sets, and to the shared adapter with the same rank and data size. For each adapter, we sweep $\kappa$ over $\{0.1, 0.25, 0.5, 1, 2, 4, 8, 16\}$ in units of the even share, select the value with the lowest prompt-disjoint NLL, and report the \aime{} accuracy of the resulting model. The shared adapters at 30K (ranks 128 and 64) and 3K (rank 128) are retrained copies of the configurations in Table~\ref{tab:main}, whose original results are .583, .572, and .548. Shrinkage lowers held-out NLL and improves \aime{} in all six settings for both designs. The per-expert adapters benefit much more, with NLL gains of $0.001$ to $0.095$ compared with $0.001$ to $0.032$ for the shared adapters. Their best $\kappa$ ranges from $0.25$ to $1$, compared with $1$ to $8$ for the shared adapters, each of which is trained on many even shares. After each design is shrunk at its own best $\kappa$, the shared adapter remains ahead on \aime{} at 30K with rank 64 and at 3K with rank 128, and the two designs perform similarly in the other four settings.

\begin{table*}[t]
\centering\footnotesize
\setlength{\tabcolsep}{5pt}
\begin{tabular}{lcccc@{\hspace{14pt}}cccc}
\toprule
& \multicolumn{4}{c}{\pelora{}} & \multicolumn{4}{c}{\method{}} \\
\cmidrule(lr){2-5}\cmidrule(lr){6-9}
& \multicolumn{2}{c}{held-out NLL} & \multicolumn{2}{c}{\aime{}} & \multicolumn{2}{c}{held-out NLL} & \multicolumn{2}{c}{\aime{}} \\
Setting & trained & shrunk ($\kappa$) & trained & shrunk & trained & shrunk ($\kappa$) & trained & shrunk \\
\midrule
30K, $r{=}128$ & .765 & .758 (0.25) & .565 & .594 & .753 & .752 (1) & .583 & .597 \\
30K, $r{=}64$  & .758 & .754 (0.25) & .556 & .567 & .768 & .764 (2) & .565 & .593 \\
30K, $r{=}32$  & .758 & .757 (0.25) & .552 & .554 & .758 & .757 (1) & .558 & .562 \\
3K, $r{=}128$  & .827 & .809 (0.25) & .499 & .532 & .893 & .861 (8) & .539 & .593 \\
3K, $r{=}64$   & .892 & .834 (1)    & .513 & .572 & .818 & .813 (2) & .545 & .569 \\
3K, $r{=}32$   & .968 & .873 (1)    & .493 & .562 & .841 & .828 (4) & .527 & .556 \\
\bottomrule
\end{tabular}
\caption{Post-hoc shrinkage across data sizes and ranks, at the $\kappa$ with the lowest held-out NLL.}
\label{tab:shrinkall}
\end{table*}

\section{\aime{} Across the Sharing Family}
\label{app:ladderaime}
\begin{figure}[t]
\centering
\includegraphics[width=\columnwidth]{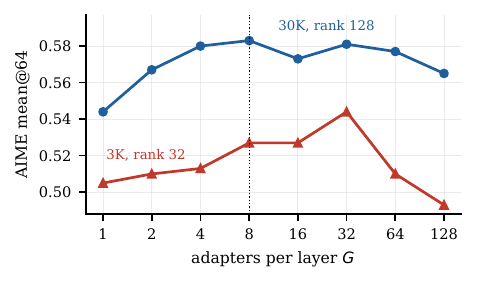}
\caption{\aime{} mean@64 across the sharing family (3K at rank 32, 30K at rank 128).}
\label{fig:ladderaime}
\end{figure}
Figure~\ref{fig:ladderaime} shows \aime{} accuracy across the family, at the best learning rate for each $\G$. At both data sizes, both ends of the family underperform intermediate designs. At 30K, one adapter per layer and one per expert reach 0.544 and 0.565, compared with 0.583 for the best design. At 3K, they reach 0.505 and 0.493, compared with 0.544.

\section{Deletion on the 3K Adapter}
\label{app:surgery3k}
For the 3K-trained rank-128 \pelora{} adapter, the two removals change held-out NLL in the same directions as on the 30K set. Removing the cold experts' adapters changes it by $-0.0050$, and removing the same number of random adapters changes it by $+0.0012$. \aime{} accuracy increases slightly under both removals, from 0.499 to 0.507 and 0.524.

\section{Reinforcement Learning}
\label{app:rl}
\begin{figure}[t]
\centering
\includegraphics[width=\columnwidth]{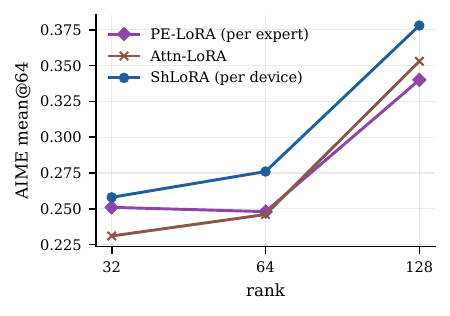}
\caption{Reinforcement learning on DAPO-Math-17K: \aime{} mean@64 after 160 steps.}
\label{fig:rl}
\end{figure}
Figure~\ref{fig:rl} shows reinforcement learning from the base model on DAPO-Math-17K with the same adapter designs, using the best learning rate for each setting ($10^{-5}$ at ranks 32 and 64 and $2\times10^{-5}$ at rank 128), token-level importance sampling, and routing replay. \method{} reaches 0.258, 0.276, and 0.378 at ranks 32, 64, and 128, compared with 0.251, 0.248, and 0.340 for \pelora{} and 0.231, 0.246, and 0.353 for \attnlora{}.

\section{Science and Coding Results}
\label{app:ood}
\begin{table}[t]
\centering\small
\begin{tabular}{@{}llccc@{}}
\toprule
Benchmark & Method & $r{=}32$ & $r{=}64$ & $r{=}128$ \\
\midrule
\multirow{3}{*}{GPQA} & \attnlora{} & .516 & .492 & .530 \\
 & \pelora{} & .527 & .539 & .515 \\
 & \method{} & \textbf{.562} & \textbf{.562} & \textbf{.556} \\
\midrule
\multirow{3}{*}{LCB} & \attnlora{} & .229 & .221 & .227 \\
 & \pelora{} & .226 & .230 & .227 \\
 & \method{} & \textbf{.241} & \textbf{.240} & \textbf{.249} \\
\bottomrule
\end{tabular}
\caption{GPQA-Diamond and LiveCodeBench v6 (LCB) accuracy of the 3K-trained models.}
\label{tab:ood}
\end{table}
Table~\ref{tab:ood} gives the full results on GPQA-Diamond and LiveCodeBench discussed in Section~\ref{sec:generality}. GPQA-Diamond accuracy is averaged over 8 samples per question, and LiveCodeBench reports pass@1 over 4 samples per problem. Each entry is the best over the learning rates evaluated on that benchmark.

\section{Ling-mini-2.0 on s1K and BS-3K}
\label{app:lingbs}
\begin{figure}[t]
\centering
\includegraphics[width=\columnwidth]{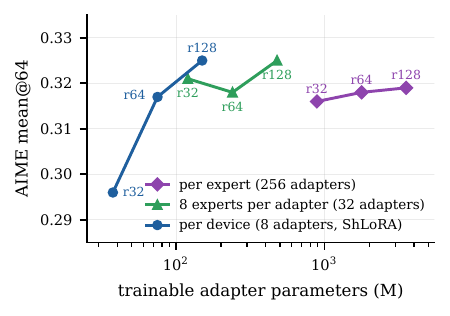}
\caption{Ling-mini-2.0 on s1K: \aime{} against trainable adapter parameters (ranks 32--128 per line).}
\label{fig:ling}
\end{figure}
\begin{table}[t]
\centering\footnotesize
\setlength{\tabcolsep}{2.5pt}
\begin{tabular}{lcccc}
\toprule
Design & Adapters & $r{=}32$ & $r{=}64$ & $r{=}128$ \\
\midrule
per expert (\pelora{}) & 256 & .320 & .339 & .317 \\
8 experts per adapter & 32 & \textbf{.337} & .337 & \textbf{.355} \\
per device (\method{}) & 8 & .323 & \textbf{.340} & .339 \\
\bottomrule
\end{tabular}
\caption{\aime{} mean@64 of Ling-mini-2.0 fine-tuned on BS-3K.}
\label{tab:lingbs}
\end{table}
Figure~\ref{fig:ling} compares the designs on s1K against their trainable adapter parameters. Table~\ref{tab:lingbs} repeats the comparison on BS-3K, with the same training setup as the Qwen3-30B-A3B runs on that set. At ranks 32, 64, and 128, the trainable adapter parameters are 0.89, 1.8, and 3.5B for \pelora{}, 120, 239, and 478M with 8 experts per adapter, and 37, 75, and 149M for \method{}. \method{} at rank 64 matches the best per-expert model with $32\times$ fewer expert-adapter parameters. Sharing among eight experts at rank 128 gives the most accurate model.

\section{Deletion on Ling-mini-2.0}
\label{app:ling}
For the rank-128 \pelora{} adapter trained on s1K, removing the adapters of the 28\% coldest experts leaves \aime{} accuracy unchanged (0.321, compared with 0.319), and so does removing the same number of random adapters (0.320). In contrast, accuracy drops to 0.292 when the adapters of the other 72\% of experts are removed and to 0.102 when all expert adapters are removed.

\section{Held-Out Sets and Likelihood Evaluation}
\label{app:heldout}
Because the source corpus contains multiple solutions per problem, a random validation split shares prompts with the training set. We therefore compute held-out NLL on a prompt-disjoint set of 128 mathematics examples drawn from a different shard of the same corpus and converted with the same template. Likelihood is computed with teacher forcing over assistant tokens in bf16 and averaged per example. Differences between two checkpoints are computed on the same examples. Sequences are truncated at 4,096 tokens.

\section{Hyperparameters}
\label{app:hparams}
Supervised fine-tuning uses Megatron's Adam optimizer with decoupled weight decay ($\beta = (0.9, 0.95)$, weight decay $10^{-4}$, gradient clipping at 1.0), linear warmup followed by cosine decay to one tenth to one half of the peak learning rate, bf16, and sequences of up to 16,384 tokens. The global batch is 96 sequences on the 3K sets and the 30K set and 16 on s1K. Training runs for 7 epochs on the 3K sets and for 5 epochs on s1K and the 30K set. The peak learning rate is swept over $\{10^{-4}, 2\!\times\!10^{-4}, 5\!\times\!10^{-4}, 10^{-3}, 2\!\times\!10^{-3}\}$. LoRA uses $\alpha = 2r$, no dropout, Kaiming-initialized $A$, and zero-initialized $B$, and is applied to the fused query-key-value and output projections of attention and to the fused gate-up and down projections of every expert. Training uses expert parallelism over eight devices with full activation recomputation and the router in fp32. Reinforcement learning uses GSPO with group-normalized advantages on DAPO-Math-17K for 160 steps, with 128 prompts per step, 8 rollouts per prompt, mini-batches of 32 prompts, prompts of up to 2,048 tokens, responses of up to 4,096 tokens, a clipping range of $3\!\times\!10^{-4}$ and $4\!\times\!10^{-4}$, no KL or entropy term, token-level importance-sampling correction between the rollout engine and the trainer, and routing replay. \aime{} is evaluated with 64 samples per problem at temperature 1.0 and top-$p$ 0.7, with up to 16,384 generated tokens, and we report the mean accuracy.

\section{Serving: Kernel, Baseline, and Protocol}
\label{app:serving}

This appendix provides the details behind Section~\ref{sec:systems}: the kernel for per-device adapters, the behavior of the per-expert baseline, the measurement protocol, and the full results. All numbers are measured with vLLM 0.25 on one node of eight H100 GPUs serving Qwen3-30B-A3B (48 layers, 128 experts, top-8 routing, and expert parallelism over 8 devices unless stated otherwise), with identical attention adapters for both designs and, in the decode measurements, one request per tenant.

\subsection{The kernel for per-device adapters}
\label{app:serving-kernel}

\paragraph{Rows and tables.}
A decode step with $q$ tokens on a device produces $8q$ rows for the down projection of the experts, one for each routed (token, expert) pair, each with its own input, the intermediate activation of the expert, and its own output position. For the gate-up projection, whose input is the hidden state of the token, it produces one row per token, whose result is broadcast to the routed slots of the token. Since the adapter is shared per tenant, the weights of a row depend only on its tenant, which is the same in every layer. The engine therefore builds a per-tenant list of row indices once per decode step and reuses it in all 48 layers. The routing matters only through expert parallelism: a device must add the adapter output only to the rows whose expert it holds, and these rows change from layer to layer. In each layer, extra programs in the launch that computes $xA^\top$ (one per 256 routed rows) therefore read the router output and mark the rows that the device holds. The launch that computes $(xA^\top)B^\top$ adds its output only to these rows, so no separate masking kernel is needed. Under CUDA-graph capture, the step is replayed with a fixed layout, and the list is written outside the graph before each replay.

\paragraph{Layout and launch.}
Each program processes a block of 16 rows of one tenant. We use two equivalent layouts at decode. The \emph{bounded} layout assigns one block to each tenant, which is valid because a decode step holds at most one request, and thus at most 8 rows, per tenant. A step that violates this bound raises an error instead of truncating. The \emph{contiguous} layout packs the rows of all tenants into one array with prefix offsets and a block-to-tenant map built on the device at each step. It launches $\lceil R/16\rceil + K$ programs for $R$ rows and $K$ tenants, that is, the occupied blocks plus at most one spare block per tenant, which exits immediately. The contiguous layout has no per-tenant bound and is used for prefill chunks and for the throughput measurements at EP8. At decode, the two layouts agree within 1\% at the engine level.

\paragraph{Programs.}
The down-projection ($x A^\top$, with an input width of 2048 or 768) is split along its input dimension into $S$ partial programs per block, with $S=4$ below 32 tokens, $S=2$ up to 127 tokens, and $S=1$ beyond. The up-projection ($h B^\top$) adds the $S$ partial results and runs one program per block and 128-wide output tile, and the rank fits in one tile, whose width equals $r$. We chose these settings by sweeping tile sizes and split factors on a single GPU. They trade the number of programs against the overhead per program and matter only for small batches, where the GPU would otherwise be underutilized.

\paragraph{Correctness.}
We validate the kernel inside the engine with real adapter weights. A shadow check compares the output of every adapter call with a reference implementation element by element, and a mixed-batch check serves tenants with and without adapters in the same batch.

\subsection{The per-expert baseline}
\label{app:serving-baseline}
The fused MoE-LoRA operator of vLLM 0.25.0 (\path{vllm/lora/ops/triton_ops/fused_moe_lora_op.py}) stores one low-rank pair per resident expert for each tenant slot and applies the pairs expert by expert. This version is the state of the art for serving \pelora{}: it includes the optimizations that AWS contributed to this operator, available from vLLM 0.15.0 onward \citep{aws2026multilora}, and later improvements such as a one-shot kernel, added in May 2026, that computes both low-rank products in one program. Later releases up to vLLM 0.32.0 (October 2026) leave the kernels that compute its low-rank products unchanged on NVIDIA GPUs. In every layer, it sorts the rows of each tenant by expert and pads the rows of each expert to a block size $b$ that vLLM selects from the number of tokens ($b=16$ up to 32 tokens, 32 up to 96, and 64 up to 512). It allocates $8T + 128(b-1)$ rows per slot for $T \geq 16$ tokens, that is, 136 blocks per tenant at 32 tokens. The remaining blocks of each tenant start, read its padded row count, and exit. One program per occupied block computes both low-rank products sequentially. We measured the cost of each component on a single GPU by changing one factor at a time: filling only the 16 local experts instead of 128, routing 7 of 8 tokens away, or running its program structure on our rows. Per layer at rank 32, the alignment kernels take 7~$\mu$s at 16 tenants and 36~$\mu$s at 256 tenants. The empty programs take 5~$\mu$s and 126~$\mu$s at the same tenant counts, which is 33\% of its kernel time at 256 tenants. Running its sequential two-product program on our rows adds 29--42~$\mu$s on the gate-up side at 16--128 tenants. On a single GPU with 32 tenants and 16 local experts at rank 32, the vLLM kernel takes 52.4~$\mu$s per layer, or 59.7~$\mu$s with its alignment kernels, and our kernel 16.1~$\mu$s. Our kernel with per-expert instead of per-tenant weights takes 19.9~$\mu$s. The cost of the vLLM operator therefore comes from its padded grid and sequential program rather than from the number of weights. At rank 128, its program requires 255 registers and spills to local memory. The four-fold increase between two and four tenants in Figure~\ref{fig:serving}(a) arises from the occupancy rule of its launcher combined with this spill. While the number of programs is below $1.5\times$ the number of streaming multiprocessors, the launcher splits the output width of each program into several parts and runs eight warps per program (three parts for the gate-up projection, grid $24{\times}2{\times}2$ at one tenant). Above this threshold, it runs one unsplit program with four warps (grid $32{\times}2{\times}5$ at four tenants). Each occupied gate-up program then computes all six 128-wide output tiles instead of two, with half the warps, and the slowest launches increase from $34$ to $181$~$\mu$s at the 90th percentile. At rank 32, the same switch costs little because the program does not spill (158--168 registers). Beyond the switch, additional tokens add occupied programs that run in parallel, and the kernel time therefore grows slowly with further tenants.

\subsection{Measurement protocol}
\label{app:serving-protocol}

\paragraph{Plateau step.}
Each engine step is time-stamped on every worker. For a configuration with $q$ tenants, each tenant has one request that generates 264 tokens. A short untimed pass first loads every adapter, a first full pass then fills the prefix cache, and we time the second pass over the same prompts. The plateau step is the median interval between consecutive step starts over the steps in which all $q$ requests are decoding, which excludes prefill, the ramp-up, and the tail. Throughput is $q$ divided by the plateau step, per node at EP8 and per replica at EP4 and EP2.

\paragraph{Tenant sweep and extension.}
We increase the number of tenants until the engine cannot start because the per-tenant adapters exceed device memory, until the KV cache cannot hold all $q$ requests (fewer than 100 decode steps at full concurrency), or until throughput falls below 93\% of its best value. Beyond this point, the same batch of requests is served with $k_{\mathrm{tot}}$ tenants and $k_{\mathrm{res}}$ resident slots in $\lceil k_{\mathrm{tot}}/k_{\mathrm{res}}\rceil$ turns, and adapter loading between turns falls outside the measured steps. The hollow markers in the figures show the plateau step at the resident count within these turns. Two details matter for this setting. First, serving in turns requires cached prompts, since chunked prefill of long prompts otherwise prevents full concurrency. Second, the per-step adapter management cost of vLLM grows with the number of adapters in its CPU cache beyond the GPU slots ($+6$~ms per step at 128 extra cached adapters). We therefore set the CPU cache to the resident count for \method{} at all contexts and for \pelora{} at contexts of 64 and 1,780 tokens. At 8,192 and 16,384 tokens, the CPU cache of \pelora{} holds up to 320, 160, 80, or 40 adapters at ranks 16--128, a limit set by node memory, since its adapter files take 1.6--13~GB per tenant. The step time of \pelora{} does not depend on this cache. With these settings, the points served in turns stay within $0.98$--$1.02$ of the resident throughput at the memory limit or peak of each design at EP8.

\paragraph{End-to-end serving.}
The end-to-end results in Section~\ref{sec:systems} are measured with \texttt{vllm bench serve} against a running server, using a random data set with fixed prompt and output lengths, 512 requests, a fixed maximum concurrency, and one tenant per request drawn uniformly from all tenants. We report output tokens per second over the whole run. Each design uses the setting with the highest throughput over the concurrency (128 or 256), the maximum number of running sequences (32 to 128), and, for \pelora{}, the number of resident adapter slots (\texttt{max\_loras}, 8 to 128). Tenants beyond the resident slots are loaded from CPU memory by the engine. Table~\ref{tab:closed-ep} reports the results at EP4 and EP2.

\paragraph{Smaller expert-parallel groups.}
At EP4 and EP2, with replicas of 4 or 2 devices, \method{} keeps one adapter per group of 16 experts. Each device then holds two or four groups, and the kernel adds the group as a grid dimension while keeping the same tables. We measure one replica per node with the other devices idle and report its throughput.

\subsection{End-to-end serving}
\label{app:serving-e2e}

\begin{figure}[t]
\centering
\includegraphics[width=\columnwidth]{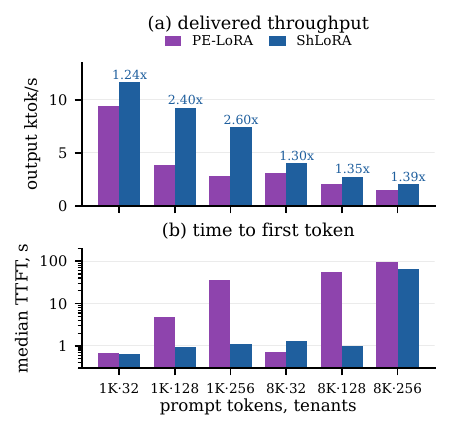}
\caption{End-to-end serving at EP8 and rank 32. (a) Output throughput. (b) Median time to first token.}
\label{fig:closed}
\end{figure}

\begin{table}[t]
\centering\scriptsize
\setlength{\tabcolsep}{2.5pt}
\begin{tabular}{lcccc}
\toprule
prompt, tenants & \pelora{} (slots) & \method{} & ratio & TTFT (s) \\
\midrule
1,024, 32  & 9.4 (32) & 11.6 & 1.24 & 0.7 / 0.6 \\
1,024, 128 & 3.9 (64) & 9.3  & 2.40 & 4.8 / 0.9 \\
1,024, 256 & 2.9 (64) & 7.5  & 2.60 & 36 / 1.1 \\
8,192, 32  & 3.1 (32) & 4.0  & 1.30 & 0.7 / 1.3 \\
8,192, 128 & 2.0 (32) & 2.8  & 1.35 & 54 / 1.0 \\
8,192, 256 & 1.5 (32) & 2.0  & 1.39 & 97 / 66 \\
\bottomrule
\end{tabular}
\caption{Output ktok/s of Figure~\ref{fig:closed} (\pelora{} slots in parentheses). TTFT: \pelora{} / \method{}.}
\label{tab:closed}
\end{table}

\begin{table}[t]
\centering\scriptsize
\setlength{\tabcolsep}{2pt}
\begin{tabular}{@{}lcccc@{}}
\toprule
EP, prompt, tenants & \pelora{} (slots) & \method{} & ratio & TTFT (s) \\
\midrule
4, 1,024, 32  & 7.6 (32) & 9.8 & 1.30 & 0.7 / 0.7 \\
4, 1,024, 128 & 3.0 (32) & 7.7 & 2.58 & 34 / 0.9 \\
4, 8,192, 32  & 2.5 (16) & 3.3 & 1.30 & 16 / 6.6 \\
4, 8,192, 128 & 1.7 (32) & 2.4 & 1.39 & 67 / 56 \\
2, 1,024, 32  & 2.5 (8)  & 7.0 & 2.80 & 52 / 0.8 \\
2, 1,024, 128 & 1.8 (16) & 3.9 & 2.14 & 79 / 34 \\
2, 8,192, 32  & 1.3 (8)  & 1.6 & 1.25 & 137 / 120 \\
2, 8,192, 128 & 0.25 (16) & 1.2 & 4.97 & 787 / 161 \\
\bottomrule
\end{tabular}
\caption{End-to-end serving at EP4 and EP2 (rank 32, one replica). Columns as in Table~\ref{tab:closed}.}
\label{tab:closed-ep}
\end{table}

Figure~\ref{fig:closed} and Table~\ref{tab:closed} report the throughput observed by clients. Each request has 1,024 or 8,192 prompt tokens and 1,024 output tokens and belongs to a randomly drawn tenant. Each design uses its best setting (Appendix~\ref{app:serving-protocol}). At 32 tenants, both designs keep all adapters resident, and the ratio, $1.24$--$1.30\times$, is close to that of the decode step. At 128 and 256 tenants, the best setting of \pelora{} keeps 32--64 adapters resident and loads the others from CPU memory as requests arrive. In three of these four settings, its median time to first token (TTFT) rises to 4.8--54~s, whereas \method{}, which keeps every tenant resident, stays at 0.9--1.1~s. As a result, \method{} delivers $1.35$--$2.60\times$ more output tokens per second. With 8,192-token prompts and 256 tenants, the best setting of \method{} runs at most 96 requests at a time, since running more of them lowers its throughput, and \pelora{} runs a median of 60 because only 32 of its adapters are resident. Both queue the remaining requests for a minute or longer, and the ratio is $1.39\times$. The same protocol gives ratios of $1.30$--$2.58\times$ at EP4 and $1.25$--$4.97\times$ at EP2 (Table~\ref{tab:closed-ep}).

\subsection{Full results}
\label{app:serving-results}

\begin{table}[t]
\centering\footnotesize
\setlength{\tabcolsep}{3pt}
\begin{tabular}{lcccc}
\toprule
$r$ & \pelora{} limit & \method{} peak & peak & kernel \\
\midrule
16  & 6.39 (192) & 9.76 (256) & 1.5$\times$ & 3.0--4.0$\times$ \\
32  & 4.69 (96)  & 9.02 (320) & 1.9$\times$ & 3.3--4.3$\times$ \\
64  & 2.99 (64)  & 6.94 (256) & 2.3$\times$ & 3.6--4.4$\times$ \\
128 & 1.08 (32)  & 4.41 (160) & 4.1$\times$ & 9--14$\times$ \\
\bottomrule
\end{tabular}
\caption{Decode ktok/s per node at a 1,780-token context (tenants in parentheses) and \method{} speedups.}
\label{tab:serving}
\end{table}

\begin{figure*}[t]
\centering
\includegraphics[width=\textwidth]{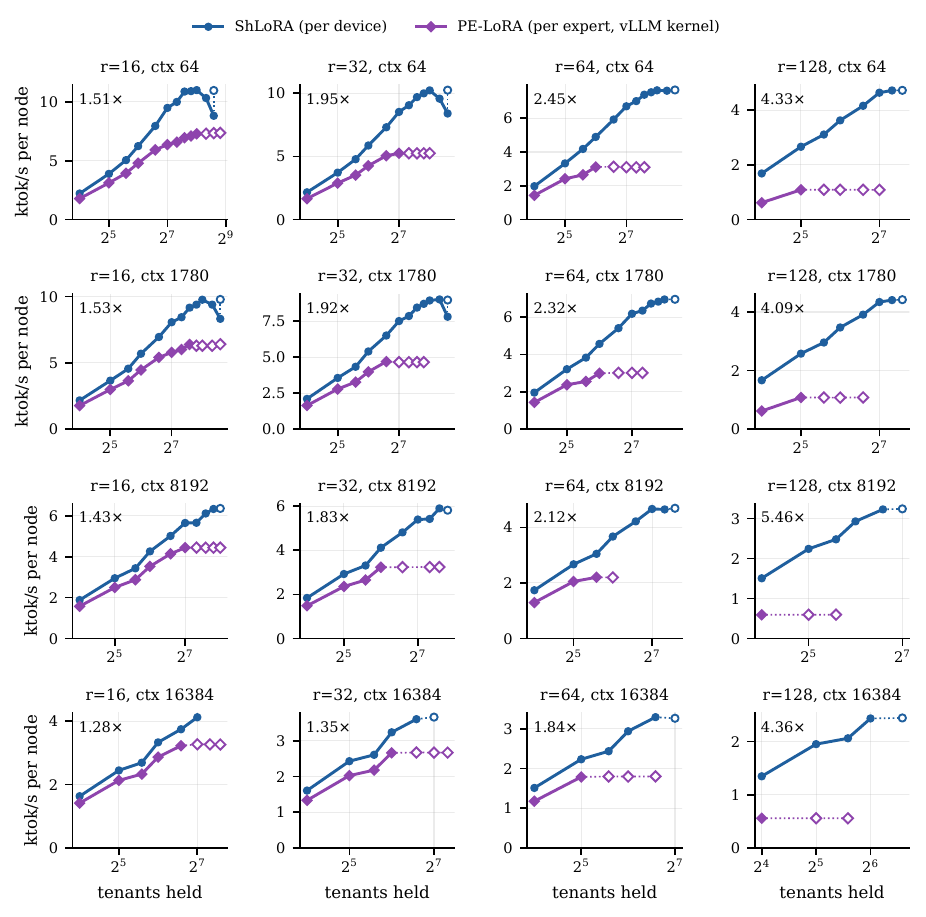}
\caption{Decode throughput per node at EP8 for every rank and context. Hollow markers: tenants served in turns. Numbers: ratio of the best resident points of the two designs.}
\label{fig:serving-grid}
\end{figure*}

Table~\ref{tab:serving} lists the best decode throughput of each design at a context of 1,780 tokens, together with the adapter kernel speedup, which we measure with 64-token prompts at 16--128 tenants (4--32 tenants at rank 128). Figure~\ref{fig:serving-grid} shows the full EP8 results. Table~\ref{tab:serving-ctx} lists the peak ratio for each context and rank. At equal tenant counts, the ratio at rank 32 is 1.29--1.62 at a context of 64 tokens, 1.28--1.39 at 1,780 tokens, and 1.24--1.27 at 8,192 tokens. Table~\ref{tab:serving-ep} lists the peaks with smaller expert-parallel groups. Since the per-expert adapter memory grows with the number of experts per device, the engine cannot start \pelora{} even with 16 tenants at rank 128 at EP4 and at ranks 64 and 128 at EP2 (dashes). Without attention adapters, the curves at contexts of 8,192 and 16,384 tokens match those with attention adapters within 2\%. The attention LoRA kernels that both designs share therefore do not affect the comparison. At very large tenant counts with short contexts (320--512 tenants at a context of 64 tokens), the throughput of \method{} starts to decline.

\paragraph{Kernel time breakdown.}
For \method{}, the profiler shows two adapter kernels, the split-K down-projection and the up-projection, each launched for both expert projections, which gives 192 launches per step. No other adapter-related kernels are launched. The attention LoRA kernels, which are identical for both designs (about 1.6~ms per step at 32 tenants), are excluded. With one token per device, the two kernels take $5.9$ and $7.9$~$\mu$s per layer at rank 32, close to the launch overhead, which yields the fixed cost of $0.66$~ms in Figure~\ref{fig:serving}(a). Above 16 tenants, the marginal cost is $10$--$15$~$\mu$s per token at rank 32, with no upward trend up to 512 tenants, and $32$--$38$~$\mu$s at rank 128 up to 128 tenants. The marginal cost of the down-projection increases where the split rule halves $S$ (at 32 and 128 tokens) and stays flat in between. For the vLLM operator, the fused kernel takes $11.5$~$\mu$s per launch at one token and $95$~$\mu$s at 128 tokens (rank 32), and the sorting and alignment kernels take $0.3$--$0.9$~ms per step. The same profiles also show 97 additional buffer-filling launches per step for the vLLM operator ($0.09$~ms), which we do not count.

\begin{table}[t]
\centering\footnotesize
\setlength{\tabcolsep}{3.5pt}
\begin{tabular}{lcccc}
\toprule
context & r=16 & r=32 & r=64 & r=128 \\
\midrule
64    & 1.51 & 1.95 & 2.45 & 4.33 \\
1780  & 1.53 & 1.92 & 2.32 & 4.09 \\
8192  & 1.43 & 1.83 & 2.12 & 5.46 \\
16384 & 1.28 & 1.35 & 1.84 & 4.36 \\
\bottomrule
\end{tabular}
\caption{Ratio of the best decode throughput per node of \method{} to that of \pelora{} at EP8.}
\label{tab:serving-ctx}
\end{table}

\begin{table}[t]
\centering\scriptsize
\setlength{\tabcolsep}{3pt}
\begin{tabular}{llccc}
\toprule
 & $r$ & \pelora{} limit & \method{} peak & ratio \\
\midrule
EP4 & 16  & 4.89 (96)  & 8.06 (256) & 1.65 \\
    & 32  & 3.14 (48)  & 7.63 (256) & 2.44 \\
    & 64  & 1.38 (16)  & 5.79 (224) & 4.20 \\
    & 128 & --- & 3.66 (128) & --- \\
EP2 & 16  & 2.40 (32)  & 5.24 (256) & 2.19 \\
    & 32  & 1.38 (16)  & 5.05 (192) & 3.66 \\
    & 64  & --- & 3.82 (128) & --- \\
    & 128 & --- & 2.14 (64)  & --- \\
\bottomrule
\end{tabular}
\caption{Best decode ktok/s per replica at EP4 and EP2 and a 1,780-token context (tenants in parentheses).}
\label{tab:serving-ep}
\end{table}